\documentclass[10pt,twocolumn,letterpaper]{article}

\usepackage[pagenumbers]{cvpr} 

\usepackage{graphicx}
\graphicspath{{./}{fig/}{./fig/}{../fig/}{latex/fig/}}

\usepackage{cuted} 

\usepackage{currfile} 

\usepackage{caption} 

\usepackage{tikz}
\usetikzlibrary{arrows.meta,positioning,fit,calc}
\usepackage{booktabs}
\usepackage{multirow}
\definecolor{cvprblue}{rgb}{0.21,0.49,0.74}
\usepackage[pagebackref,breaklinks,colorlinks,allcolors=cvprblue]{hyperref}
\hypersetup{pdftitle={Bad-Case-Driven Targeted Synthetic Augmentation for Fine-Grained Recognition},
            pdfauthor={Nannan Shi}}

\def\confName{CVPR}
\def\confYear{2027}

\title{Bad-Case-Driven Targeted Synthetic Augmentation for Fine-Grained Recognition}

\author{Nannan Shi\\
\texttt{shinannan321@gmail.com}}

\begin{document}
\maketitle
\begin{abstract}
Text-to-image (T2I) augmentation pipelines typically spread their generation budget uniformly over classes or tasks, reinforcing canonical appearances the downstream model already recognizes. We instead condition generation on the failures of the \emph{specific deployed model}: a stronger VLM attributes each validation error to a renderable visual cause---a keyword (\emph{glossy\_reflection}) or a sentence (``two bowls partially overlapping, defeating counting'')---failure patterns are aggregated under per-class quotas, and the attribution text is injected verbatim into the T2I prompt, keeping only samples a strict open-set verifier still assigns to the intended class. Budget, generator, verifier and training match a uniform, task-driven baseline, so allocation is the only variable. On fine-grained fabric classification with abundant real data and a small synthesis budget---our primary setting---targeted allocation wins 3/3 seeds ($+1.04$ macro-F1, $+2.9$ on the weakest class), while uniform allocation falls \emph{below} the no-synthesis baseline. Under the baseline's own pure-synthetic protocol it gains $+5.1$ and $+1.3$ macro-F1 on CV-Bench and MMVP. Replacing every model role with a $7\times$ larger judge preserves the advantage when synthetic data supplements real data, but erases it when synthetic data is the only training signal---a scope condition we report rather than hide. Multi-seed ablations falsify two intuitive fixes (lenient verification, real-image duplication), a dose sweep shows the first quarter of targeted budget captures 57\% of the gain, and single-run comparisons here are shown to be dominated by training variance ($\pm0.3$ overall).
\end{abstract}
    
\section{Introduction}
\label{sec:intro}

Synthetic data from text-to-image (T2I) diffusion models~\cite{rombach2022high,podell2024sdxl,flux2024} has become a standard tool for improving visual recognition: generate images per class, filter with a verifier, and fine-tune~\cite{he2023synthetic,azizi2023synthetic,sariyildiz2023fake,trabucco2024effective}. The dominant design decision in these pipelines---\emph{where to spend the generation budget}---is usually resolved trivially: uniformly across classes~\cite{visionfoundry2026} or by attribute-diversity heuristics~\cite{dunlap2023diversify,shipard2023diversity}. We argue this wastes most of the budget. A deployed model does not fail uniformly; it fails on specific visual configurations---faded denim that reads as cotton, partially overlapping objects that defeat counting. Uniform synthesis keeps re-teaching canonical appearances the model already masters, while the failure modes that actually cap accuracy receive no targeted supervision. In our fabric benchmark, the no-synthesis baseline already scores 88.2\% overall, yet its weakest class sits at 59.8\%: the headroom is concentrated precisely where uniform allocation spends the least marginal effort.

We propose a bad-case-driven allocation strategy (Fig.~\ref{fig:pipeline}). Given a deployed classifier, we (i) collect its validation failures; (ii) ask a stronger VLM to attribute each failure to a \emph{renderable} visual cause: a task-specific keyword such as \emph{glossy\_reflection} in the fabric task, or a free-form sentence such as \emph{``two black bowls are partially overlapping and nested, creating ambiguity in counting''} in the open-ended VQA regime; (iii) aggregate attributions into confusion patterns with per-class minimum quotas; (iv) inject the attribution text verbatim into the T2I prompt---alongside an entity pool for diversity and an explicit class anchor---to synthesize \emph{boundary} examples that reproduce the confusing configuration while remaining identifiable; and (v) retain only samples that pass a strict open-set verification by the VLM. The uniform baseline shares every component---generator, verifier, budget, training recipe---so that allocation is the only manipulated variable. Where VisionFoundry asks what the \emph{task} needs, we ask what the \emph{deployed model} lacks.

Executing this idea correctly is less straightforward than it sounds. The attribution is a \emph{hypothesis}: the attributing VLM cannot inspect the classifier's internals, so each stated cause may be a plausible confabulation, and its quality must be validated by downstream effect rather than assumed. The generation-verification stage works against itself: the most valuable samples are by construction the hardest to verify---an open-set verifier passes only 51\% of hard cotton examples versus 100\% of easy denim---while the obvious remedy, a lenient verifier, is net-harmful. Finally, the measurement is treacherous: seed-to-seed variance under \emph{identical} data is $\pm0.31$ points overall and $\pm21.7$ on a 23-sample class, and an answer-format confound (unparseable outputs dropping from 13.5\% to 4\% after any fine-tuning) masquerades as capability gain. Several intermediate ``wins we obtained in single runs did not survive a three-seed protocol; single-run deltas at this scale are not interpretable~\cite{picard2021torch,bouthillier2021accounting}.

Three design choices matter more than they appear, and each was reached by falsifying a simpler alternative: (i) attribution must name a \emph{renderable} visual configuration, not a generic category label---generic option lists collapse into one dominant bucket and produce prompts too vague to steer a generator; (ii) pattern aggregation needs explicit per-class quotas, because failure counts inherit the class imbalance and would starve exactly the rare classes the method targets; (iii) verification must stay strict, and where the generator cannot comply (exact counts render correctly only 10\% of the time) the answer should be relabeled from the image rather than the sample discarded.

\noindent\textbf{Contributions.}
\begin{itemize}
  \item A bad-case-driven synthetic augmentation pipeline in which renderable VLM failure attributions (task-specific keywords to free-form sentences) directly condition T2I synthesis, with per-class quotas and strict open-set verification (Sec.~\ref{sec:method}).
  \item Three-seed evidence in two regimes that allocation---not volume---drives gains at matched budgets: real-data augmentation on DeepFashion fabric classification (+0.53 overall, 3/3 seeds; weakest classes +2.9/+1.8), and pure-synthetic training on MMVP/CV-Bench (+1.1/+3.3 over uniform, the latter $27\times$ measured seed variance) (Sec.~\ref{sec:experiments}).
  \item Ablations that falsify two intuitive fixes (lenient verification; real-image duplication for T2I-infeasible classes), plus mechanism analyses: boundary ceding via error-flow accounting, verifier asymmetry (pass rates 51\% vs.\ 100\% across confusable classes), synthesis poisoning, an answer-format confound in benchmark fine-tuning (13.5\%$\to$4\% parse failures), and a count-then-relabel protocol recovering $10\times$ sample efficiency on counting tasks (Secs.~\ref{sec:ablation}--\ref{sec:analysis}).
\end{itemize}

\section{Related Work}
\label{sec:related}

\noindent\textbf{Synthetic data for visual recognition.}
With the maturing of text-to-image diffusion models~\cite{rombach2022high,podell2024sdxl,flux2024}, synthetic images have become a practical substitute for, or supplement to, real training data: generating class-conditional images improves ImageNet classifiers~\cite{azizi2023synthetic,sariyildiz2023fake}, supports zero-shot transfer~\cite{he2023synthetic,shipard2023diversity}, strengthens representation learning~\cite{tian2023stablerep}, and diffusion-based editing of real seeds serves as semantic augmentation~\cite{trabucco2024effective,dunlap2023diversify}. Almost all of these pipelines scale along \emph{volume}: budget is allocated uniformly per class or by generic diversity heuristics, and the question of \emph{where} a fixed budget should be spent is rarely isolated as an experimental variable. The closest work in spirit is feedback-guided synthesis for imbalanced classification~\cite{hemmat2023feedback}, which uses classifier feedback to steer \emph{class-level} sampling priors; we move the feedback one level deeper, conditioning the \emph{content} of each generated image on a linguistic attribution of an individual failure---from class-level reweighting to failure-pattern-level prompt conditioning. VisionFoundry~\cite{visionfoundry2026} is our direct baseline: from only a task name, an LLM expands (question, answer, T2I-prompt) triples, images are rendered by a T2I model, and a VLM verifier checks that the answer-determining fact is visible, yielding +6.7/+10.5 points on MMVP/CV-Bench-3D for Qwen2.5-VL-3B~\cite{bai2025qwen25vl}. VisionFoundry is model-agnostic---it asks what the \emph{task} needs; we ask what the \emph{deployed model} lacks. We adopt their protocol and benchmarks as our uniform-allocation control, \emph{reimplemented} with our generator and verifier (FLUX.1-dev, Qwen3-VL-32B) rather than their proprietary stack: the comparison therefore isolates allocation within one fixed system, and makes no claim of beating the VisionFoundry system itself.

\definecolor{cTrainee}{HTML}{C0392B}
\definecolor{cJudge}{HTML}{D35400}
\definecolor{cRule}{HTML}{7D3C98}
\definecolor{cT2I}{HTML}{1F618D}
\definecolor{cTrain}{HTML}{1E8449}
\definecolor{cMute}{HTML}{34495E}
\definecolor{cShade}{HTML}{E8ECEF}
\definecolor{cBubble}{HTML}{FFF8E1}

\begin{figure*}[t]
\centering
\begin{tikzpicture}[
  font=\footnotesize,
  stg/.style={rounded corners=3pt, draw=none, text width=2.30cm, align=center,
              inner sep=3pt, minimum height=1.00cm, text=white, anchor=north west},
  gst/.style={rounded corners=3pt, draw=cMute, dashed, line width=0.5pt, fill=cShade,
              text width=2.30cm, align=center, inner sep=3pt, minimum height=1.00cm,
              text=black, anchor=north west},
  thumb/.style={inner sep=0pt, draw=black!35, line width=0.4pt, anchor=north west},
  ar/.style={-{Stealth[length=4.6pt,width=3.8pt]}, line width=0.9pt},
  mycap/.style={font=\scriptsize, align=center, anchor=north, text=black!80}
]
\def\dx{2.86}
\def\yA{0}
\def\yT{-1.22}
\def\yB{-3.60}

\node[anchor=west,font=\scriptsize\bfseries] at (0,1.40) {Roles:};
\foreach \i/\c/\t in {0/cTrainee/{the VLM being improved},
                      1/cJudge/{a stronger VLM, as judge},
                      2/cRule/{deterministic rules},
                      3/cT2I/{a text-to-image model}}{
  \fill[\c,rounded corners=1pt] (0.92+\i*3.92,1.30) rectangle ++(0.23,0.19);
  \node[anchor=west,font=\scriptsize] at (1.22+\i*3.92,1.40) {\t};
}

\node[anchor=west,font=\small\bfseries,text=cTrainee] at (0,0.70)
  {Ours\,---\,generation is driven by the mistakes of \emph{one specific deployed model}};
\node[stg,fill=cTrainee] at (0*\dx,\yA) {\textbf{Its own failures}\\[0.5pt]\scriptsize the errors \emph{this} model makes};
\node[stg,fill=cJudge]   at (1*\dx,\yA) {\textbf{Attribute}\\[0.5pt]\scriptsize name the visual cause};
\node[stg,fill=cRule]    at (2*\dx,\yA) {\textbf{Allocate}\\[0.5pt]\scriptsize patterns $+$ class quotas};
\node[stg,fill=cT2I]     at (3*\dx,\yA) {\textbf{Synthesize}\\[0.5pt]\scriptsize cause text enters prompt};
\node[stg,fill=cJudge]   at (4*\dx,\yA) {\textbf{Verify}\\[0.5pt]\scriptsize keep iff class still read};
\node[stg,fill=cTrain]   at (5*\dx,\yA) {\textbf{Fine-tune}\\[0.5pt]\scriptsize add to real training set};
\foreach \i in {1,...,5}{\draw[ar] (\i*\dx-0.53,\yA-0.50) -- (\i*\dx-0.03,\yA-0.50);}

\node[thumb] at (0*\dx,\yT) {\includegraphics[width=1.06cm]{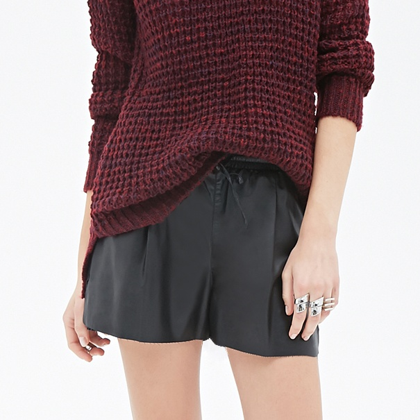}};
\node[thumb] at (0*\dx+1.14,\yT) {\includegraphics[width=1.06cm]{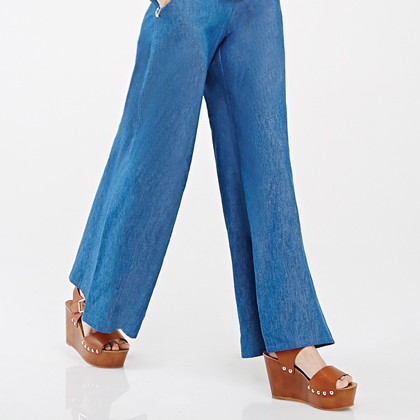}};
\node[mycap,text width=3.6cm] at (0*\dx+1.14,\yT-1.10) {real failures of this model};
\node[rounded corners=3pt,fill=cBubble,draw=cJudge,line width=0.5pt,text width=5.05cm,
      align=left,inner sep=3pt,anchor=north west,font=\scriptsize] at (1*\dx,\yT)
      {\textcolor{cJudge}{\bfseries the judge names the cause, verbatim:}\\[1pt]
       \emph{``smooth dark shorts with slight sheen and a drawstring waist''} {\tiny(leather$\to$cotton)}\\[1pt]
       \emph{``faded blue wide-leg pants with visible weave texture''} {\tiny(denim$\to$cotton)}};
\node[thumb] at (3*\dx+0.60,\yT) {\includegraphics[width=1.06cm]{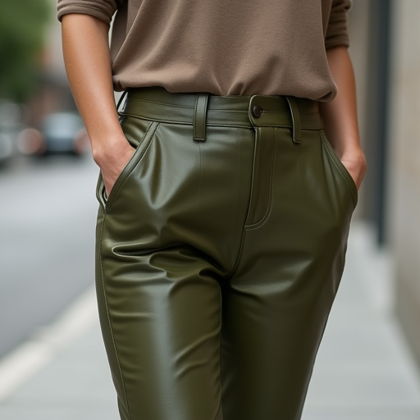}};
\node[thumb] at (4*\dx+0.08,\yT) {\includegraphics[width=1.06cm]{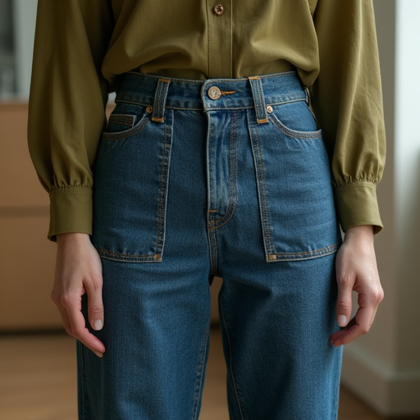}};
\node[circle,fill=cTrain,text=white,inner sep=0.6pt,font=\tiny\bfseries] at (3*\dx+1.52,\yT-0.12) {\checkmark};
\node[circle,fill=cTrain,text=white,inner sep=0.6pt,font=\tiny\bfseries] at (4*\dx+1.00,\yT-0.12) {\checkmark};
\node[mycap,text width=4.6cm] at (3*\dx+1.40,\yT-1.10) {generated boundary cases, kept by the verifier};
\draw[ar,cJudge] (0*\dx+2.30,\yT-0.53) -- (1*\dx-0.03,\yT-0.53);
\draw[ar,cT2I] (1*\dx+4.91,\yT-0.53) -- (3*\dx+0.54,\yT-0.53);

\node[anchor=west,font=\small\bfseries,text=black!85] at (0,-3.24)
  {Task-driven baseline\,---\,generation is driven only by the task name};
\node[gst] at (0*\dx,\yB) {\textbf{Task name only}\\[0.5pt]\scriptsize no model feedback};
\node[rounded corners=3pt,draw=cMute,dashed,line width=0.5pt,fill=white,text width=5.16cm,
      align=center,inner sep=3pt,minimum height=1.00cm,anchor=north west,text=black!85] at (1*\dx,\yB)
      {\textbf{no attribution,}\\[1pt]\textbf{no failure-driven allocation}};
\node[gst] at (3*\dx,\yB) {\textbf{Synthesize}\\[0.5pt]\scriptsize class name only};
\node[gst] at (4*\dx,\yB) {\textbf{Verify}\\[0.5pt]\scriptsize identical rule};
\node[gst] at (5*\dx,\yB) {\textbf{Fine-tune}\\[0.5pt]\scriptsize identical recipe};
\foreach \i in {1,3,4,5}{\draw[ar,cMute,dashed] (\i*\dx-0.53,\yB-0.50) -- (\i*\dx-0.03,\yB-0.50);}
\foreach \i/\c in {3/cT2I,4/cJudge,5/cTrain}{
  \fill[\c,rounded corners=1pt] (\i*\dx+0.02,\yB-0.08) rectangle ++(0.09,-0.84);}
\node[rounded corners=2pt,fill=cShade,draw=none,text width=16.9cm,align=center,
      inner sep=4pt,anchor=north west,font=\scriptsize] at (0,\yB-1.22)
      {The last three stages are \textbf{identical} in both lanes\,---\,same text-to-image model, same verifier, same budget, same training recipe. \textbf{Only what drives generation differs.}};
\end{tikzpicture}
\caption{\textbf{Bad-case-driven targeted synthesis, contrasted with task-driven uniform synthesis.}
The lanes are aligned stage by stage so the single point of difference is visible at a glance. Our lane
is entered through the validation failures of \emph{one specific deployed model} (left, real photos it
misclassified): a stronger VLM names the visual cause of each failure in renderable language (centre,
verbatim), that text enters the text-to-image prompt, and only samples whose class the verifier still
recovers are kept (right, real generated outputs). The task-driven baseline is conditioned on the task
name alone, so it has neither attribution nor failure-driven allocation and produces canonical images of
the appearance the model already classifies correctly. Colours mark which \emph{kind} of model performs
each stage; the concrete models used in our experiments are listed in Sec.~\ref{sec:experiments}.}
\label{fig:pipeline}
\end{figure*}

\noindent\textbf{Hard-example mining and class imbalance.}
Classic hard-example mining reweights or resamples \emph{existing} data by loss or margin---online hard example mining~\cite{shrivastava2016training}, focal loss~\cite{lin2017focal}, hard negative sampling in contrastive learning~\cite{robinson2021contrastive}---and the long-tail literature rebalances classes by effective-number weighting or decoupled classifier retraining~\cite{cui2019class,kang2020decoupling}. Active learning~\cite{settles2009active} selects informative samples to \emph{label}, presuming they exist in an unlabeled pool, and curriculum learning~\cite{bengio2009curriculum} shapes \emph{when} samples are seen; our allocation instead shapes \emph{which} samples exist. Our setting differs on exactly this point: the informative hard examples largely do not exist in the training set at any weighting, so we synthesize them from a linguistic description of the failure mode. Our CUB experiment (Sec.~\ref{sec:ablation}) makes the contrast empirical: duplication-based upsampling of existing images---the closest classical analogue, matched to our budgets---produces no measurable effect, supporting the claim that gains come from \emph{new} boundary samples rather than re-weighted exposure.

\noindent\textbf{Failure discovery and model debugging.}
A growing line of work discovers systematic error slices of trained models: Domino finds coherent underperforming slices via cross-modal embeddings~\cite{eyuboglu2022domino}, the Spotlight surfaces contiguous error regions in representation space~\cite{deon2022spotlight}, and model failures can be distilled as latent directions~\cite{jain2023distilling}. Closest to us, Wiles~\etal~\cite{wiles2022discovering} use off-the-shelf generation and captioning to surface bugs in vision models. These methods stop at \emph{diagnosis}; our pipeline closes the loop from a discovered failure to targeted training data, and validates the diagnosis end-to-end: if the attributions carried no information about the model's true failure modes, synthesis conditioned on them could not consistently beat uniform synthesis at matched budget (it does, in all three of our testbeds).

\noindent\textbf{VLM-as-judge and data verification.}
Model-based judges are now standard for filtering training data and evaluating outputs~\cite{zheng2023judging,cobbe2021training}. We document a systematic \emph{asymmetry} when the judge filters deliberately-hard synthetic positives: an open-set verifier disproportionately rejects hard positives of confusable classes (pass rate 51\% for cotton vs.\ 100\% for denim in our setting), biasing the surviving distribution toward easy examples. Counter-intuitively, our ablation shows that relaxing the verifier to save those hard positives is net-harmful; strictness buys label purity that outweighs the lost examples. For counting---where T2I prompt compliance is only 10\%, consistent with known counting deficiencies of text-conditioned generators~\cite{paiss2023teaching}---we instead \emph{relabel} answers to match the generated image rather than discarding it, recovering nearly all of the budget.

\noindent\textbf{Evaluation practice.} Seed-induced variance is well documented in deep learning~\cite{picard2021torch,bouthillier2021accounting,dodge2019show}, yet synthetic-augmentation papers commonly report single-run deltas. We adopt three-seed reporting with count-aware per-class tolerances, and treat sub-variance differences as unreported---a discipline that changed several of our own conclusions.

\section{Method}
\label{sec:method}

\noindent\textbf{Problem setup.}
Given a classifier $f$ fine-tuned for a recognition task with classes $\mathcal{Y}$, a T2I generator $G$, and a fixed generation budget of $B$ verified images, an augmentation pipeline must decide an \emph{allocation}: how many images to generate, and with what prompts, for each region of the input space. The uniform strategy spends $B/|\mathcal{Y}|$ per class on canonical class descriptions~\cite{visionfoundry2026}. We instead condition allocation and prompt content on the observed failures of $f$, holding everything else fixed. Throughout, $f$ is Qwen3-VL-4B~\cite{qwen3vl2026}, the attribution/verification VLM $g$ is Qwen3-VL-32B, and $G$ is FLUX.1-dev~\cite{flux2024}; the design is agnostic to these choices, requiring only that $g$ is a stronger recognizer than $f$ on the target task.

\subsection{Free-Form Failure Attribution}
\label{sec:attribution}
We run $f$ on a held-out diagnosis set and collect failures $\{(x_i, y_i, \hat{y}_i)\}$. For each failure, $g$ receives the image, ground truth $y_i$, and prediction $\hat{y}_i$, and answers four questions: (Q1) is the label itself correct (yes/no/uncertain); (Q2) which class does the image actually show; (Q3) \emph{describe the visual feature that most plausibly caused the confusion}---answered with a task-specific keyword in the fabric task and a free-form sentence in the open-ended VQA regime; (Q4) confidence. Q1 doubles as label-noise screening: 6.1\% of ``failures'' in our fabric benchmark were annotation errors, which are excluded from pattern construction (and whose discovery is a useful by-product of the pipeline). Q3 is the core output: answers such as \emph{glossy\_reflection} (leather misread as cotton) or \emph{``two black bowls are partially overlapping and nested, creating ambiguity in counting''} are concrete enough to condition image synthesis.

A failed alternative motivates this design. Asking the VLM to pick from a fixed list of generic causes (\emph{color similarity}, \emph{texture ambiguity}) produced degenerate distributions---one option absorbing most failures---and prompts too vague to steer a generator. Task-adapted output spaces fix this: a small keyword vocabulary where the causes are enumerable (fabric), free-form sentences where they are not (spatial VQA). What matters is not the format but that the output names a \emph{visually renderable} configuration.

We emphasize that the attribution is a \emph{hypothesis}: $g$ cannot inspect $f$'s internal computation~\cite{jain2023distilling}, and any single sentence may be a plausible confabulation. The pipeline therefore never relies on per-attribution correctness; it validates the attribution distribution end-to-end. If attributions were uninformative about $f$'s true failure modes, synthesis conditioned on them could not outperform uniform synthesis at matched budget---which it does, consistently, in all three testbeds (Sec.~\ref{sec:experiments}).

\subsection{Pattern Aggregation with Per-Class Quotas}
\label{sec:patterns}
Attributions are grouped by (true class, predicted class) pairs and deduplicated into \emph{patterns}, each carrying a representative attribution sentence, the confusion direction, its frequency, and up to three exemplar images. The fabric benchmark yields 42 patterns from 753 failures.

Frequency-ranked selection alone is a trap: failure counts inherit the class imbalance of the evaluation set, so patterns of the majority class dominate. In an early iteration, 21 of 24 selected patterns targeted the majority class and the weakest class received none, degrading it by 17 points relative to uniform synthesis---targeted allocation was \emph{worse} than the baseline it was meant to beat. We therefore enforce a per-class minimum quota (three patterns per class, backfilled from low-frequency attributions when necessary), after which the remaining budget follows failure mass.

\subsection{Attribution-Conditioned Synthesis}
\label{sec:synthesis}
\begin{figure*}[t]
\centering
\definecolor{cQ}{HTML}{C0392B}
\definecolor{cOK}{HTML}{1E8449}
\definecolor{cPool}{HTML}{1F618D}
\definecolor{cAnc}{HTML}{1E8449}
\begin{tikzpicture}[
  im/.style={inner sep=0pt, draw=black!35, line width=0.5pt, anchor=north west},
  hd/.style={font=\small\bfseries, align=center, anchor=north},
  ok/.style={circle, fill=cOK, text=white, inner sep=1pt, font=\scriptsize\bfseries}
]
\def\w{2.60}
\def\prompt#1#2#3{A photorealistic full-body photo of a person wearing a lower garment made of
        \textcolor{cAnc}{\bfseries #1} fabric, with
        \textcolor{cPool}{pants, navy, blouse, studio background, woman, standing front}.
        Key visual detail: \textcolor{cQ}{\bfseries #3}. Despite this, the
        \textcolor{cAnc}{\bfseries #1} fabric type must remain unambiguously identifiable.}

\node[im] at (0.85,0) {\includegraphics[width=\w cm]{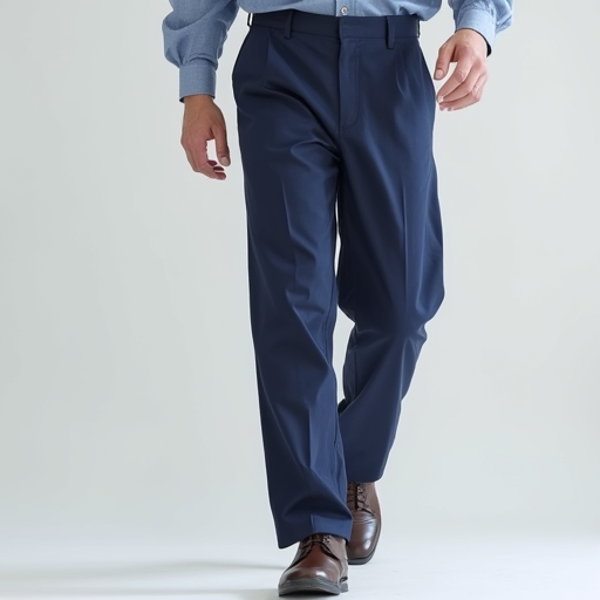}};
\node[ok] at (3.23,-0.22) {\checkmark};
\node[hd,text width=4.30cm] at (2.15,-2.68) {cotton\ \textnormal{\small(model said: denim)}};
\node[anchor=north west,text width=4.05cm,align=left,font=\scriptsize] at (0,-3.22)
     {\prompt{cotton}{denim}{similar\_color\_to\_top}};

\node[im] at (5.15,0) {\includegraphics[width=\w cm]{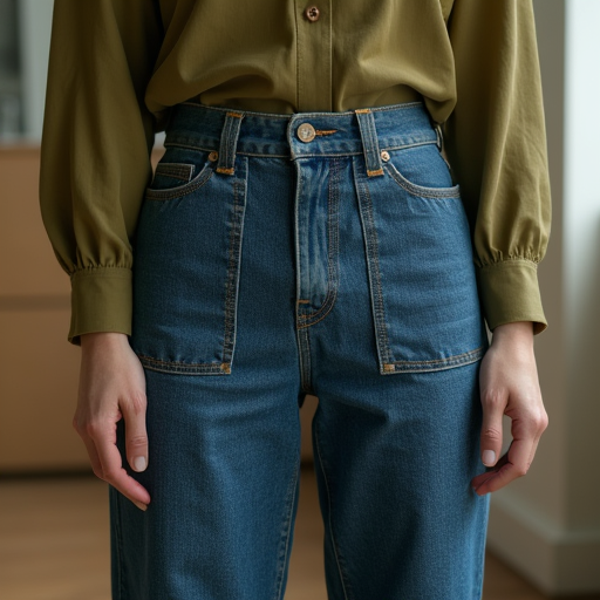}};
\node[ok] at (7.53,-0.22) {\checkmark};
\node[hd,text width=4.30cm] at (6.45,-2.68) {denim\ \textnormal{\small(model said: cotton)}};
\node[anchor=north west,text width=4.05cm,align=left,font=\scriptsize] at (4.30,-3.22)
     {\prompt{denim}{cotton}{similar\_color\_to\_top}};

\node[im] at (9.45,0) {\includegraphics[width=\w cm]{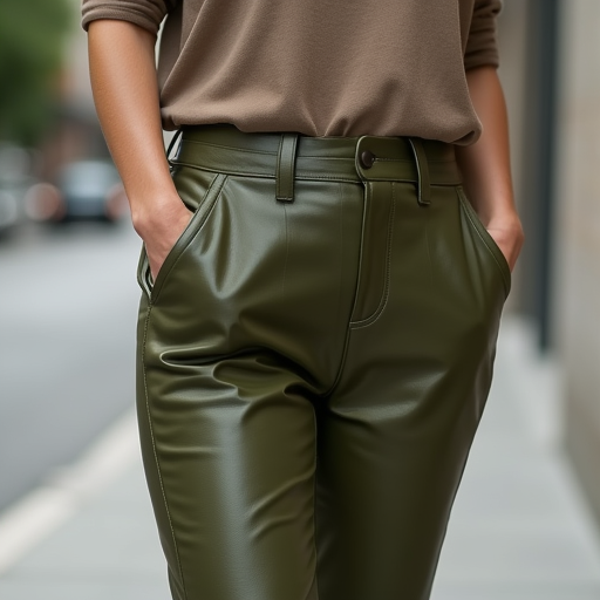}};
\node[ok] at (11.83,-0.22) {\checkmark};
\node[hd,text width=4.30cm] at (10.75,-2.68) {leather\ \textnormal{\small(model said: cotton)}};
\node[anchor=north west,text width=4.05cm,align=left,font=\scriptsize] at (8.60,-3.22)
     {\prompt{leather}{cotton}{glossy\_reflection}};

\node[im] at (13.75,0) {\includegraphics[width=\w cm]{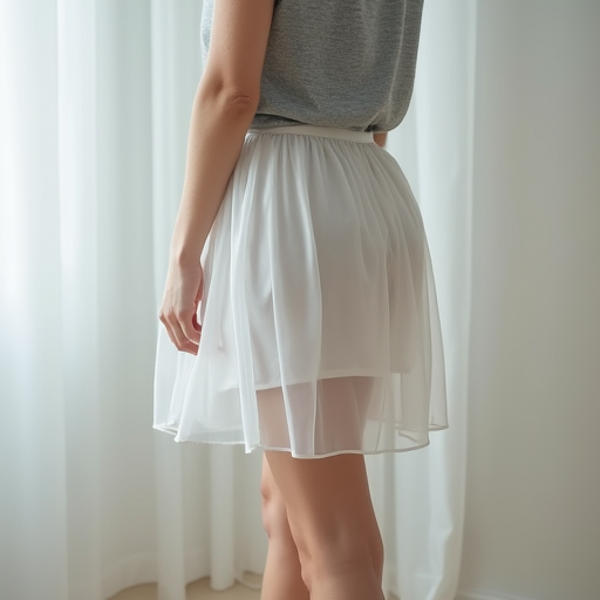}};
\node[ok] at (16.13,-0.22) {\checkmark};
\node[hd,text width=4.30cm] at (15.05,-2.68) {chiffon\ \textnormal{\small(model said: cotton)}};
\node[anchor=north west,text width=4.05cm,align=left,font=\scriptsize] at (12.90,-3.22)
     {\prompt{chiffon}{cotton}{sheer\_transparent}};

\node[anchor=north west,font=\scriptsize] at (0,{-\w-3.30})
     {\textcolor{cPool}{$\blacksquare$~diversity pool}\quad
      \textcolor{cQ}{$\blacksquare$~failure attribution, inserted verbatim (the only layer the uniform baseline lacks)}\quad
      \textcolor{cAnc}{$\blacksquare$~class anchor}};
\end{tikzpicture}
\caption{\textbf{Verifier-approved boundary samples with the exact prompt layers that produced them
(Regime 1).} Every image is a hard case for the deployed model---the class it confused is in
parentheses---yet the strict open-set verifier still recovers the intended class, which is the condition
for keeping the sample; all four are drawn from the verified pool. Each prompt composes a diversity-pool
sample (blue), the failure attribution inserted verbatim (red) and an explicit class anchor (green); the
uniform control uses the same template with the red layer removed, so it asks only for a canonical
instance of the class.}
\label{fig:qualitative}
\end{figure*}

Each pattern spawns generation specs by composing three prompt layers: (i) a \emph{diversity pool} sample---garment type, color, scene, gender, pose in the fabric task; scene and object pools in the VQA regime---preventing the collapse into a single rendering of the failure mode; (ii) the \emph{attribution text verbatim} as the key visual detail; and (iii) an explicit \emph{class anchor} (``\ldots the \{class\} must remain unambiguously identifiable''), which counteracts the attribution's pull toward the confused class. An actual assembled prompt behind a verified sample (more in Fig.~\ref{fig:qualitative}): \emph{``A photorealistic full-body photo of a person wearing a lower garment made of denim fabric, with skirt, black, polo, studio plain background, woman, standing front. Key visual detail: similar\_color\_to\_top. Despite this, the denim fabric type must remain unambiguously identifiable. Sharp focus, natural lighting, no cartoon.''} Omitting layer (iii) yields images the verifier cannot rescue; omitting layer (i) yields near-duplicates.

The uniform control replaces layers (ii)--(iii) with a canonical class description, keeping the pool, budget, generator settings, verification, and training recipe identical. Every comparison in this paper is therefore a paired, matched-budget, single-variable experiment.

\subsection{Strict Verification, and Relabeling Where Compliance Fails}
\label{sec:verify}
Each generated image is verified by $g$ answering the original task question \emph{open-set}---$g$ is not told the intended class---and a sample is retained only if $g$'s answer matches it. This deliberately rejects some intended hard positives: pass rates in our fabric benchmark range from 100\% (denim) to 51\% (cotton) precisely because hard cotton examples are designed to resemble denim, and the verifier, correctly from its own perspective, calls them denim. Overall, 61\% of generated images survive. Section~\ref{sec:ablation} shows the tempting fix---a lenient, GT-conditioned yes/no verifier (``could this plausibly be \{class\}?'')---is net-harmful: admitted label noise outweighs recovered hard positives.

Verification-by-rejection assumes the generator usually complies. Where it does not---FLUX renders an exact requested count only 10\% of the time---rejection would discard 90\% of the budget. We therefore \emph{relabel} instead: the verifier reads the generated image and its answer becomes the label, raising usable yield to nearly 100\%. This deviates from the baseline protocol, which discards and resamples; we apply it identically to both arms, so it cannot favor either.
\section{Experiments}
\label{sec:experiments}

\noindent\textbf{Protocol.}
All comparisons are matched-budget, matched-verifier, matched-training two-arm experiments; allocation (targeted vs.\ uniform) is the only variable. Every number is the mean $\pm$ std over \textbf{three independent training runs} on identical data and hyperparameters; run-to-run variability stems from training nondeterminism, which we measure directly (Sec.~\ref{sec:analysis}). We never report a single-run delta, and with three runs per cell we report win counts and effect-to-dispersion ratios rather than formal significance tests. Because per-class accuracy on $n$ samples quantizes at $100/n$ points, we use a count-aware per-class tolerance of \emph{2.5 misclassified images}, i.e., $\max(1.5, 250/n)$ points, and make no claims on classes with $n<50$. Training is full-parameter SFT of Qwen3-VL-4B on 24 GPUs ($\sim$40 min/run); generation uses FLUX.1-dev at $512^2$; attribution and verification use Qwen3-VL-32B at temperature~0, making the data side deterministic given the failure set. The pipeline cost for the fabric benchmark is modest: 753 attribution and 6{,}720 verification calls, 6{,}720 FLUX generations across both arms, and six training runs---only training needs repetition.

\subsection{Regime 1: Real Training Data + Synthetic Augmentation}
\label{sec:exp-fabric}
\noindent\textbf{Setup.}
DeepFashion-Multimodal~\cite{deepfashionmm2022} lower-garment fabric classification: 6 classes, 29{,}755 real training images, 6{,}377 validation images; the no-synthesis baseline reaches 88.19\%. This regime represents the common practical case: a strong deployed model, abundant real data, and a limited synthesis budget on top. From 753 validation failures, attribution yields 42 patterns (6.1\% of failures screened out as label noise); both arms then generate exactly 3{,}360 images each and pass through the identical verifier, and each arm's verified survivors ($\sim$2{,}000; 61\% pass rate for the targeted arm) are added in full on top of the full real training set---budgets are matched at the generation stage.

\begin{table}[t]
\centering
\small
\setlength{\tabcolsep}{5pt}
\begin{tabular}{lrcc}
\toprule
Class & $n$ & No-synth. & $\Delta$ vs.\ uniform \\
\midrule
Leather & 353 & 81.30 & $\mathbf{+2.93 \pm 0.91}$ \\
Chiffon & 356 & 59.83 & $\mathbf{+1.78 \pm 0.99}$ \\
Denim & 2628 & 92.43 & $\mathbf{+1.12 \pm 0.68}$ \\
Cotton & 3006 & 89.02 & $-0.40 \pm 0.23$ \\
Knitted & 23 & 82.61 & $0.00 \pm 4.35$ \\
\midrule
\textbf{Overall} & 6377 & 88.19 & $\mathbf{+0.53}$ \\
\multicolumn{4}{r}{\footnotesize targeted $88.32 \pm 0.22$ vs.\ uniform $87.78 \pm 0.11$, 3/3 seeds} \\
\midrule
\textbf{macro-F1}$_{n\ge50}$ & 4 cls & 82.19 & $\mathbf{+1.04}$ \\
\multicolumn{4}{r}{\footnotesize targeted $82.60$ vs.\ uniform $81.56$ ($<$ no-synth.\ 82.19)} \\
\bottomrule
\end{tabular}
\caption{\textbf{Regime 1 (real + synthetic), DeepFashion fabric.} Targeted vs.\ uniform allocation at matched budget, 3-seed mean$\pm$std. All three sub-baseline classes improve; the majority class cedes within tolerance; $n{=}23$ is undecidable. Under macro-F1---the metric of record for this cotton-dominated validation set (3{,}006/6{,}377)---the margin widens to $+1.04$ and uniform allocation falls \emph{below} the no-synthesis baseline.}
\label{tab:fabric}
\end{table}

\noindent\textbf{Results (Tab.~\ref{tab:fabric}).}
Targeted allocation wins overall in 3/3 seeds: $88.32\pm0.22$ vs.\ $87.78\pm0.11$ ($+0.53$, $2.4\times$ the pooled std). Under macro-F1 over the four classes with $n\ge50$---the appropriate metric of record here, since cotton alone is 3{,}006 of 6{,}377 validation samples---the margin widens to $+1.04$ (82.60 vs.\ 81.56), and the uniform arm lands \emph{below} the no-synthesis baseline (82.19): at this budget, spending it on canonical appearances is worse than not synthesizing. The per-class deltas show the expected reallocation signature. All three sub-baseline classes improve---leather $+2.93\pm0.91$, chiffon $+1.78\pm0.99$, denim $+1.12\pm0.68$---while the majority class pays a small, within-tolerance price (cotton $-0.40\pm0.23$, against a tolerance of 1.5). The 23-sample knitted class is statistically undecidable ($0.00\pm4.35$; a single flipped image moves it by 4.3 points) and we make no claim on it. Notably, uniform synthesis \emph{also} helps some classes---the point is not that uniform data is useless, but that at a fixed budget the targeted arm converts the same number of images into systematically better placed supervision. Section~\ref{sec:analysis} traces exactly which images flip.

\subsection{Regime 2: Pure-Synthetic Training on MMVP and CV-Bench}
\label{sec:exp-vf}
\noindent\textbf{Setup.}
Following the VisionFoundry protocol~\cite{visionfoundry2026}, no real training data is used; this regime isolates what the synthetic data itself teaches. CV-Bench~\cite{tong2024cambrian} (2{,}638 items over Count/Depth/Relation/Distance) is split 50/50 into a diagnosis half (339 zero-shot failures, half on Count) and a test half never seen by the pipeline; MMVP~\cite{tong2024eyes} (300 items) is held out entirely and probes transfer. Both arms generate (question, answer, image) triples---uniform by task name vs.\ targeted by attribution---matched at 1{,}727 verified samples after count-relabeling (Sec.~\ref{sec:verify}), which is forced by generator compliance ranging from 100\% on Depth/Relation prompts to 10\% on exact counts.

\begin{table}[t]
\centering
\footnotesize
\setlength{\tabcolsep}{3pt}
\begin{tabular}{lccc}
\toprule
Benchmark & Targeted (ours) & Uniform & $\Delta$ \\
\midrule
CV-Bench (test) & $\mathbf{79.91 \pm 0.08}$ & $76.62 \pm 0.12$ & $+3.29$ \\
MMVP & $\mathbf{75.67 \pm 0.58}$ & $74.56 \pm 0.51$ & $+1.11$ \\
\midrule
\multicolumn{4}{l}{\scriptsize\emph{Dose sweep} ($\Delta$ on CV-Bench): strong $+3.34$,} \\
\multicolumn{4}{l}{\scriptsize medium $+3.29$, minimal $\approx 0$} \\
\bottomrule
\end{tabular}
\caption{\textbf{Regime 2 (pure-synthetic), VisionFoundry protocol.} Matched 1{,}727 verified triples per arm, 3-seed mean$\pm$std, medium dose (2 epochs, LR $5{\times}10^{-6}$). Zero-shot baselines: MMVP 76.00; CV-Bench-test 74.15 naive / 86.02 parseable-subset (Sec.~\ref{sec:exp-vf}).}
\label{tab:vf}
\end{table}

\noindent\textbf{Results (Tab.~\ref{tab:vf}).}
At the best-behaved dose (2 epochs, LR $5{\times}10^{-6}$), targeted allocation wins decisively: CV-Bench-test $79.91\pm0.08$ vs.\ $76.62\pm0.12$ ($+3.29$, $27\times$ the pooled std) and MMVP $75.67\pm0.58$ vs.\ $74.56\pm0.51$ ($+1.11$)---the latter showing that patterns diagnosed on CV-Bench transfer to a disjoint benchmark. A hyperparameter sweep confirms the ordering: at a strong dose targeted still leads by $+3.3$/$+4.7$ while both arms show forgetting; at a minimal dose the arms converge because the data barely moves the weights. \emph{Whenever training moves the weights, targeted allocation is ahead.}

\noindent\textbf{The answer-format confound.}
Zero-shot Qwen3-VL-4B emits unparseable answers on 13.5\% of CV-Bench items and any SFT reduces this to 4\%, so exact-match scoring conflates format normalization with capability (74.15 naive vs.\ 86.02 parseable-subset for the zero-shot baseline). We report both metrics; neither arm exceeds the parseable-subset baseline at 1.7K pure-synthetic samples. Both arms receive the identical format benefit, so their difference cannot be format-driven (details in supplementary).

\subsection{Ablations: Two Intuitive Fixes, Falsified}
\label{sec:ablation}
\begin{table}[t]
\centering
\small
\setlength{\tabcolsep}{3.5pt}
\begin{tabular}{lcc}
\toprule
Configuration & $\Delta$ vs.\ uniform & Wins \\
\midrule
Ours: strict verify + pure targeted & $\mathbf{+0.53}$ & 3/3 \\
(a) lenient verify + dup.\ gate & $-0.13 \pm 0.06$ & 0/3 \\
(b) strict verify + dup.\ gate & $-0.10 \pm 0.13$ & 1/3 \\
\midrule
CUB-200: weighted vs.\ uniform dup. & $-0.12$ (null) & --- \\
\bottomrule
\end{tabular}
\caption{\textbf{Ablations (3 seeds each), fabric benchmark.} Both intuitive fixes fail: lenient verification admits harmful label noise; duplication upsampling adds no boundary information (confirmed cross-dataset on CUB-200).}
\label{tab:ablation}
\end{table}

Two natural ``improvements'' to the pipeline were each evaluated with three seeds on the fabric benchmark (Tab.~\ref{tab:ablation}). Together with the main recipe, these are \emph{all} configurations we evaluated under the multi-run protocol; no losing variant is omitted.

\noindent\textbf{(a) Lenient verification hurts.}
Replacing open-set verification with a lenient GT-conditioned yes/no check---motivated by the verifier asymmetry of Sec.~\ref{sec:analysis}, which rejects 49\% of intended hard cotton positives---drops performance to $-0.13\pm0.06$ vs.\ uniform, losing in 3/3 seeds. The admitted borderline and mislabeled images cost more than the recovered hard positives gain: verifier strictness is a feature, not a bug.

\noindent\textbf{(b) Duplication upsampling is not synthesis.}
Replacing the synthetic quota of unrenderable classes with $3\times$ duplication of real images---classical resampling~\cite{shrivastava2016training,cui2019class} grafted onto the pipeline---loses or ties ($-0.10\pm0.13$). On CUB-200~\cite{cub2011}, where T2I cannot render species-level features and \emph{all} classes fall back to duplication, there is no effect at any budget from 2K to 6K images ($85.79\pm0.02$ vs.\ $85.90\pm0.08$). Re-exposing existing pixels adds no boundary information; new verified samples do. This null result also bounds applicability (Sec.~\ref{sec:limitations}).

\subsection{Ablation: Does the Pipeline Depend on One Judge?}
\label{sec:ablation-judge}
\begin{table}[t]
\centering
\footnotesize
\setlength{\tabcolsep}{3pt}
\begin{tabular}{llccc}
\toprule
& & \multicolumn{2}{c}{macro-F1} & \\
\cmidrule(lr){3-4}
Benchmark & Judge scale & uniform & \textbf{targeted} & $\Delta$ \\
\midrule
\multirow{3}{*}{\shortstack[l]{DeepFashion\\ \emph{real + synth.}}}
 & 32B (main)            & 81.56 & \textbf{82.60} & $\mathbf{+1.04}$ \\
 & 235B verifier         & $81.91_{\pm.21}$ & $\mathbf{82.33_{\pm.69}}$ & $\mathbf{+0.42}$ \\
 & 235B end-to-end       & $81.91_{\pm.21}$ & $\mathbf{82.83_{\pm.43}}$ & $\mathbf{+0.92}$ \\
\midrule
\multirow{3}{*}{\shortstack[l]{CV-Bench\\ \emph{pure synth.}}}
 & 32B (main)            & $57.04_{\pm.97}$ & $\mathbf{62.16_{\pm.12}}$ & $\mathbf{+5.12}$ \\
 & 235B verifier         & $72.55_{\pm.33}$ & $70.84_{\pm.17}$ & $-1.71$ \\
 & 235B end-to-end       & $73.15_{\pm.41}$ & $73.09_{\pm1.10}$ & $-0.06$ \\
\midrule
\multirow{3}{*}{\shortstack[l]{MMVP\\ \emph{pure synth.}}}
 & 32B (main)            & $74.34_{\pm.48}$ & $\mathbf{75.65_{\pm.58}}$ & $\mathbf{+1.31}$ \\
 & 235B verifier         & $75.19_{\pm.19}$ & $74.61_{\pm.02}$ & $-0.58$ \\
 & 235B end-to-end       & $76.44_{\pm.19}$ & $76.00_{\pm.00}$ & $-0.44$ \\
\bottomrule
\end{tabular}
\caption{\textbf{Judge-scale robustness (3 seeds per cell).} Every role filled by Qwen3-VL-32B is replaced by Qwen3-VL-235B-A22B, at the verifier only or end-to-end (attribution, prompt authoring, verification), with image pools regenerated from scratch; both arms receive the identical upgrade. The targeted advantage survives every configuration in the \emph{real\,+\,synthetic} regime but vanishes in the \emph{pure-synthetic} regime once the judge is strong. DeepFashion macro-F1 averages the four classes with $n{\ge}50$.}
\label{tab:judge}
\end{table}

Every model role in the pipeline---failure attribution, prompt authoring, verification---is filled by Qwen3-VL-32B, which shares a pretraining lineage with the 4B trainee. If the measured gain merely encoded that shared prior, replacing the judge should erase it. We therefore substitute Qwen3-VL-235B-A22B, a model $7\times$ larger, in two escalating configurations: \emph{verifier only}, and \emph{end-to-end} (attribution, prompt authoring, and verification), regenerating both arms' image pools from scratch and re-running three seeds per cell. Both arms receive the identical upgrade, so allocation remains the only variable (Tab.~\ref{tab:judge}).

\noindent\textbf{The advantage survives where synthetic data is a patch.}
On DeepFashion, targeted allocation stays ahead under every configuration: $+1.04$ (32B), $+0.42$ (235B verifier), $+0.92$ (235B end-to-end). The end-to-end 235B pipeline is in fact the strongest configuration we measured (82.83 macro-F1), exceeding the original 32B pipeline---the mechanism is reproducible under a different judge rather than an artifact of one model's idiosyncrasies.

\noindent\textbf{It vanishes where synthetic data is the whole diet.}
On CV-Bench and MMVP the sign flips to a statistical tie once the judge is strong ($-0.06$ and $-0.44$ end-to-end). The cause is visible in the absolute numbers: upgrading the judge lifts \emph{both} arms sharply, and lifts the uniform arm more (CV-Bench uniform $57.04\!\to\!73.15$, $+16.1$ F1; targeted $62.16\!\to\!73.09$, $+10.9$). These two benchmarks are trained on 100\% synthetic data, so the synthetic pool is not a patch on real supervision but the entire training signal; when it is the whole diet, its \emph{quality} dominates its \emph{placement}, and a stronger verifier removes precisely the label noise that uniform allocation suffered from. Consistent with the headroom analysis above, this locates the method's value in the regime it was designed for---an already-trained model with real data and a small synthesis budget---and we state it as a scope condition rather than a defect.

\noindent\textbf{A latent recipe fragility, exposed and fixed.}
Swapping judges also surfaced a defect in our own aggregation step that a same-judge experiment could never reveal. Patterns are counted by \emph{distinct} attribution strings, so a more verbose judge fragments the same failure mode into more patterns: 235B produced 322 patterns where 32B produced 42, and because the majority class contributes the most failures, its share of the generation budget inflated from 45\% to 67\% while the rarest class collapsed from 7\% to 1\% (23 surviving images). Enforcing per-class budget shares---the quota mechanism of Sec.~\ref{sec:verify}, applied at the pattern-aggregation level rather than only as a floor---recovers $+0.76$ macro-F1 and $+2.66$ on the weakest class (chiffon $62.61\!\to\!65.27$), and is the difference between the ``faithful swap'' ($+0.16$) and end-to-end ($+0.92$) rows. The general lesson: \emph{never let a judge's verbosity leak into budget allocation}; couple pattern counts to class quotas explicitly.

\subsection{Ablation: Allocation Dose}
\label{sec:ablation-dose}
\begin{figure}[t]
\centering
\includegraphics[width=\columnwidth]{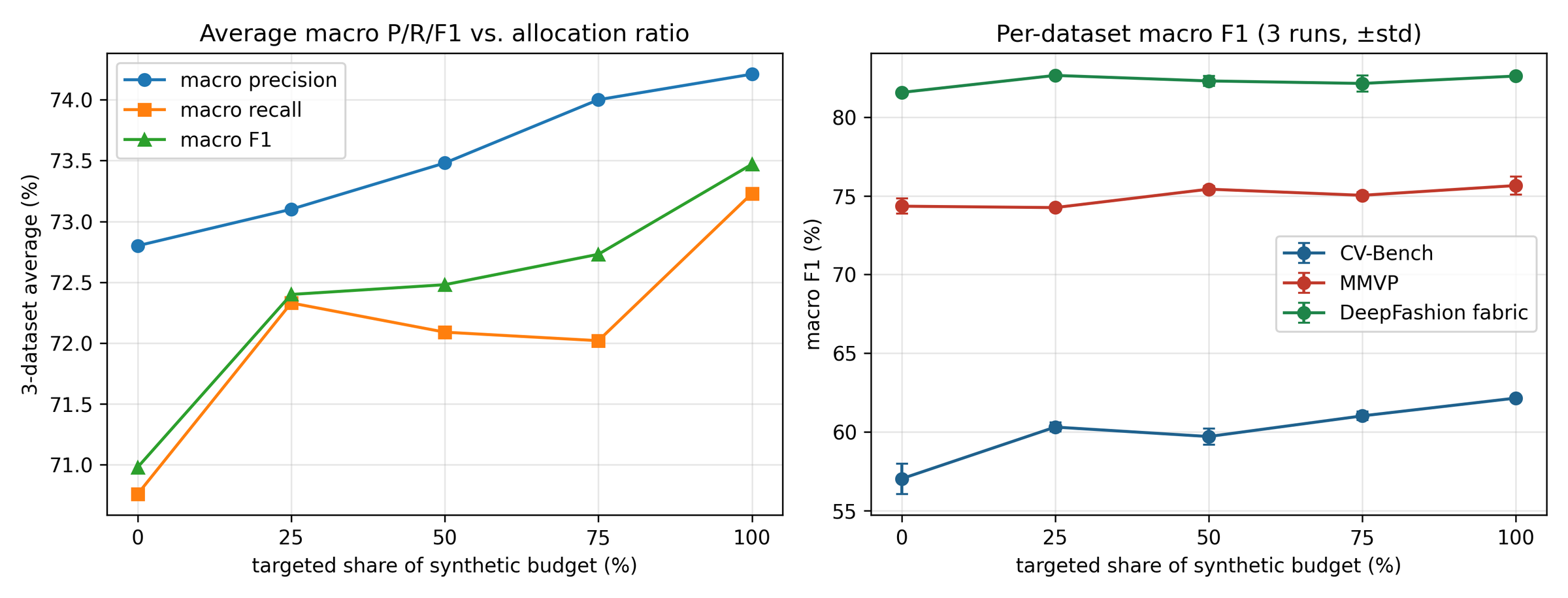}
\caption{\textbf{Allocation dose sweep.} With total budget fixed, we vary the targeted share of the synthetic pool from 0\% (pure uniform) to 100\%, three seeds per point, 18 runs total. Left: average macro precision/recall/F1 over the three benchmarks. Right: per-benchmark macro-F1. Gains are front-loaded---the first 25\% of targeted data captures 57\% of the total improvement---and pure targeted allocation is best on all three averaged metrics.}
\label{fig:dose}
\end{figure}

Allocation need not be binary. Holding the total budget fixed, we sweep the targeted share $r\in\{0,25,50,75,100\}\%$ with three seeds per point (18 runs; Fig.~\ref{fig:dose}). The three-benchmark average macro-F1 rises from $70.98$ at $r{=}0$ to $73.47$ at $r{=}100$, with all three averaged metrics maximized at pure targeted allocation. The marginal return is strongly front-loaded---0\% to 25\% already captures 57\% of the total gain---so the recipe degrades gracefully under partial adoption. Per benchmark, CV-Bench is near-monotone ($+5.12$ end to end) while DeepFashion saturates by $r{=}25\%$ ($82.64$ vs.\ $82.60$ at $r{=}100$), consistent with a few boundary patterns carrying most of the signal there.

\section{Analysis}
\label{sec:analysis}

\noindent\textbf{Boundary ceding: where the points come from.}
Error-flow accounting explains the per-class signature of Tab.~\ref{tab:fabric}. Relative to uniform, the targeted model correctly recovers 74 minority-class images that uniform mislabels as cotton (44 denim, 16 leather, 14 chiffon), at the cost of pushing $\sim$20 borderline true-cotton images across the boundary---a net $+54$ images ($+0.53$ points, matching the overall delta). The mechanism is not a uniform infusion of knowledge but a \emph{renegotiation of the decision boundary} in confusable regions: ambiguous images previously defaulted to the majority class; targeted boundary examples teach which side they belong to. The cost is diluted across 3{,}006 cotton samples ($-0.40$) while the gain concentrates in 353-sample leather ($+2.93$)---precisely the trade a per-class-aware practitioner wants, and one invisible to overall-accuracy-only reporting.

\noindent\textbf{Verifier asymmetry.}
Open-set verification passes 100\% of generated denim but only 51\% of generated cotton: hard cotton examples are \emph{designed} to resemble denim, so the verifier---correctly from its own perspective---calls them denim. The surviving cotton set is biased toward its easier half; verifier and generator objectives are structurally opposed on exactly the samples the method values most. The tempting fix is a lenient verifier, which Sec.~\ref{sec:ablation}a shows is net-harmful, yielding a non-obvious rule: \emph{accept the asymmetric filtering and pay with budget, not with label purity}. Margin-based or bidirectionally symmetric verification remains future work.

\noindent\textbf{Synthesis poisoning is about quality, not quantity.}
When the generator cannot render a class's discriminative feature (fine-gauge knits at $512^2$), adding its synthetic images actively hurts: both arms lose 5 knitted images to cotton relative to no synthesis. The damage saturates at low volume---identical whether 154 or 417 such images are added---ruling out a dose-dependent noise effect and indicating \emph{concept drift}: the verifier-surviving ``knitted images depict only chunky, obvious knits, silently narrowing the learned concept until fine-gauge knits fall outside it. This motivates the per-class feasibility gate of Sec.~\ref{sec:verify} and, with the CUB null result, bounds applicability to domains the T2I model can render.

\noindent\textbf{Training variance dominates single-run deltas.}
An accidental natural experiment---two independent trainings on \emph{identical} data---measured pure seed variance at $\pm0.31$ points overall and $\pm21.7$ points on the 23-sample class; the three-run standard deviations observed throughout (0.08--0.58 overall) corroborate this magnitude. Calibrated against these bounds, several publishable-looking single-run conclusions we ourselves obtained did not survive the three-seed protocol: a $+4.0$ per-class win that regressed to noise, and a $+8.7$ gain with zero variance across three same-data runs that reversed sign under a sibling configuration. We recommend treating sub-variance single-run deltas as unreported~\cite{bouthillier2021accounting,dodge2019show}; three seeds tripled our compute but eliminated every false conclusion we would otherwise have published.

\noindent\textbf{What generalizes.}
Across the testbeds, the load-bearing components are stable: (i) renderable, task-adapted attribution rather than generic categorical triggers; (ii) per-class quotas enforced at pattern aggregation, breaking the failure-frequency/class-imbalance loop (Sec.~\ref{sec:ablation-judge}); (iii) strict open-set verification, with relabeling only where generator compliance collapses; (iv) multi-seed acceptance with count-aware tolerances. None is specific to fabrics or VQA; we expect transfer wherever discriminative features are T2I-renderable.

\section{Limitations}
\label{sec:limitations}
Six limitations bound our claims. \emph{(i) Attribution and component causality.} The attribution is a plausibility hypothesis validated only end-to-end; per-attribution causal fidelity is unmeasured, and the gain is not yet attributed to the pipeline's components individually (diversity pool, attribution text, class anchor)---a component ablation isolating each prompt layer is the natural next control. \emph{(ii) Verifier as confound.} The verifier's asymmetric pass rates reshape the surviving training distribution; although the identical verifier serves both arms, an explicit control imposing the targeted arm's rejection profile onto the uniform arm would fully separate allocation from filtering. \emph{(iii) Single model family.} All roles are filled from one family (Qwen3-VL) and one generator (FLUX.1-dev). We partially discharge this by re-running the pipeline with a $7\times$ larger judge (Sec.~\ref{sec:ablation-judge}): the advantage survives in the real\,+\,synthetic regime, so it is not one judge's idiosyncrasy. It is not fully discharged, since 235B stays in the same family; a cross-family judge is the direct test. The attribution/verification roles also require a VLM stronger than the trainee, bounding applicability away from the capability frontier. \emph{(iv) T2I-infeasible domains.} On CUB-200 the generator cannot render species-level features: the synthesis branch is inapplicable and duplication fallbacks show no effect (Tab.~\ref{tab:ablation}). Readers should scope our title-level claim accordingly; retrieval-based hard-example mining is the natural substitute. \emph{(v) Absolute headroom.} Pure-synthetic training did not exceed the parseable-subset zero-shot baseline at 1.7K samples; scaling laws for targeted allocation at $10\times$ budget remain open. \emph{(vi) Effect size depends on system strength.} The judge-scale ablation shows the allocation effect shrinking, and in the pure-synthetic regime vanishing, as the surrounding system improves. Our claim is therefore about allocation \emph{within a fixed system}; with a frontier-grade generator and verifier, the room targeting exploits may be substantially smaller.

\section{Conclusion}
\label{sec:conclusion}
Budget allocation, not volume, is the under-optimized axis of synthetic augmentation. Conditioning generation on renderable VLM failure attributions---with per-class quotas and strict verification---beats uniform allocation at matched budgets, most reliably where synthetic data supplements real data, and the advantage survives replacing every model role with a $7\times$ larger judge. The falsified fixes are as informative as the wins, locating the value in \emph{new, verified boundary samples placed where the model fails}.

{
    \small
    \bibliographystyle{ieeenat_fullname}
    \bibliography{main}

@article{visionfoundry2026,
  author  = {Zhou, Guanyu and Yin, Yida and Chai, Wenhao and Tong, Shengbang and Fu, Xingyu and Liu, Zhuang},
  title   = {VisionFoundry: Teaching {VLMs} Visual Perception with Synthetic Images},
  journal = {arXiv preprint arXiv:2604.09531},
  year    = {2026}
}

@inproceedings{he2023synthetic,
  author    = {He, Ruifei and Sun, Shuyang and Yu, Xin and Xue, Chuhui and Zhang, Wenqing and Torr, Philip and Bai, Song and Qi, Xiaojuan},
  title     = {Is Synthetic Data from Generative Models Ready for Image Recognition?},
  booktitle = {ICLR},
  year      = {2023}
}

@article{azizi2023synthetic,
  author  = {Azizi, Shekoofeh and Kornblith, Simon and Saharia, Chitwan and Norouzi, Mohammad and Fleet, David J.},
  title   = {Synthetic Data from Diffusion Models Improves {ImageNet} Classification},
  journal = {Transactions on Machine Learning Research},
  year    = {2023}
}

@inproceedings{sariyildiz2023fake,
  author    = {Sariyildiz, Mert Bulent and Alahari, Karteek and Larlus, Diane and Kalantidis, Yannis},
  title     = {Fake It Till You Make It: Learning Transferable Representations from Synthetic {ImageNet} Clones},
  booktitle = {CVPR},
  year      = {2023}
}

@inproceedings{trabucco2024effective,
  author    = {Trabucco, Brandon and Doherty, Kyle and Gurinas, Max and Salakhutdinov, Ruslan},
  title     = {Effective Data Augmentation with Diffusion Models},
  booktitle = {ICLR},
  year      = {2024}
}

@inproceedings{dunlap2023diversify,
  author    = {Dunlap, Lisa and Umino, Alyssa and Zhang, Han and Yang, Jiezhi and Gonzalez, Joseph E. and Darrell, Trevor},
  title     = {Diversify Your Vision Datasets with Automatic Diffusion-Based Augmentation},
  booktitle = {NeurIPS},
  year      = {2023}
}

@inproceedings{tian2023stablerep,
  author    = {Tian, Yonglong and Fan, Lijie and Isola, Phillip and Chang, Huiwen and Krishnan, Dilip},
  title     = {{StableRep}: Synthetic Images from Text-to-Image Models Make Strong Visual Representation Learners},
  booktitle = {NeurIPS},
  year      = {2023}
}

@article{hemmat2023feedback,
  author  = {Askari Hemmat, Reyhane and Pezeshki, Mohammad and Bordes, Florian and Drozdzal, Michal and Romero-Soriano, Adriana},
  title   = {Feedback Guided Data Synthesis for Imbalanced Classification},
  journal = {arXiv preprint arXiv:2310.00158},
  year    = {2023}
}

@inproceedings{shipard2023diversity,
  author    = {Shipard, Jordan and Wiliem, Arnold and Thanh, Kien Nguyen and Xiang, Wei and Fookes, Clinton},
  title     = {Diversity Is Definitely Needed: Improving Model-Agnostic Zero-Shot Classification via Stable Diffusion},
  booktitle = {CVPR Workshops},
  year      = {2023}
}

@inproceedings{rombach2022high,
  author    = {Rombach, Robin and Blattmann, Andreas and Lorenz, Dominik and Esser, Patrick and Ommer, Bj{\"o}rn},
  title     = {High-Resolution Image Synthesis with Latent Diffusion Models},
  booktitle = {CVPR},
  year      = {2022}
}

@inproceedings{podell2024sdxl,
  author    = {Podell, Dustin and English, Zion and Lacey, Kyle and Blattmann, Andreas and Dockhorn, Tim and M{\"u}ller, Jonas and Penna, Joe and Rombach, Robin},
  title     = {{SDXL}: Improving Latent Diffusion Models for High-Resolution Image Synthesis},
  booktitle = {ICLR},
  year      = {2024}
}

@misc{flux2024,
  author       = {{Black Forest Labs}},
  title        = {{FLUX.1}: Text-to-Image Model Suite},
  howpublished = {\url{https://github.com/black-forest-labs/flux}},
  year         = {2024}
}

@inproceedings{shrivastava2016training,
  author    = {Shrivastava, Abhinav and Gupta, Abhinav and Girshick, Ross},
  title     = {Training Region-Based Object Detectors with Online Hard Example Mining},
  booktitle = {CVPR},
  year      = {2016}
}

@inproceedings{lin2017focal,
  author    = {Lin, Tsung-Yi and Goyal, Priya and Girshick, Ross and He, Kaiming and Doll{\'a}r, Piotr},
  title     = {Focal Loss for Dense Object Detection},
  booktitle = {ICCV},
  year      = {2017}
}

@inproceedings{robinson2021contrastive,
  author    = {Robinson, Joshua and Chuang, Ching-Yao and Sra, Suvrit and Jegelka, Stefanie},
  title     = {Contrastive Learning with Hard Negative Samples},
  booktitle = {ICLR},
  year      = {2021}
}

@inproceedings{cui2019class,
  author    = {Cui, Yin and Jia, Menglin and Lin, Tsung-Yi and Song, Yang and Belongie, Serge},
  title     = {Class-Balanced Loss Based on Effective Number of Samples},
  booktitle = {CVPR},
  year      = {2019}
}

@inproceedings{kang2020decoupling,
  author    = {Kang, Bingyi and Xie, Saining and Rohrbach, Marcus and Yan, Zhicheng and Gordo, Albert and Feng, Jiashi and Kalantidis, Yannis},
  title     = {Decoupling Representation and Classifier for Long-Tailed Recognition},
  booktitle = {ICLR},
  year      = {2020}
}

@techreport{settles2009active,
  author      = {Settles, Burr},
  title       = {Active Learning Literature Survey},
  institution = {University of Wisconsin--Madison},
  number      = {1648},
  year        = {2009}
}

@inproceedings{eyuboglu2022domino,
  author    = {Eyuboglu, Sabri and Varma, Maya and Saab, Khaled and Delbrouck, Jean-Benoit and Lee-Messer, Christopher and Dunnmon, Jared and Zou, James and R{\'e}, Christopher},
  title     = {Domino: Discovering Systematic Errors with Cross-Modal Embeddings},
  booktitle = {ICLR},
  year      = {2022}
}

@inproceedings{deon2022spotlight,
  author    = {d'Eon, Greg and d'Eon, Jason and Wright, James R. and Leyton-Brown, Kevin},
  title     = {The Spotlight: A General Method for Discovering Systematic Errors in Deep Learning Models},
  booktitle = {ACM FAccT},
  year      = {2022}
}

@inproceedings{jain2023distilling,
  author    = {Jain, Saachi and Lawrence, Hannah and Moitra, Ankur and Madry, Aleksander},
  title     = {Distilling Model Failures as Directions in Latent Space},
  booktitle = {ICLR},
  year      = {2023}
}

@article{wiles2022discovering,
  author  = {Wiles, Olivia and Albuquerque, Isabela and Gowal, Sven},
  title   = {Discovering Bugs in Vision Models Using Off-the-Shelf Image Generation and Captioning},
  journal = {arXiv preprint arXiv:2208.08831},
  year    = {2022}
}

@inproceedings{zheng2023judging,
  author    = {Zheng, Lianmin and Chiang, Wei-Lin and Sheng, Ying and Zhuang, Siyuan and Wu, Zhanghao and Zhuang, Yonghao and Lin, Zi and Li, Zhuohan and Li, Dacheng and Xing, Eric and Zhang, Hao and Gonzalez, Joseph E. and Stoica, Ion},
  title     = {Judging {LLM}-as-a-Judge with {MT-Bench} and Chatbot Arena},
  booktitle = {NeurIPS Datasets and Benchmarks},
  year      = {2023}
}

@article{cobbe2021training,
  author  = {Cobbe, Karl and Kosaraju, Vineet and Bavarian, Mohammad and Chen, Mark and Jun, Heewoo and Kaiser, Lukasz and Plappert, Matthias and Tworek, Jerry and Hilton, Jacob and Nakano, Reiichiro and Hesse, Christopher and Schulman, John},
  title   = {Training Verifiers to Solve Math Word Problems},
  journal = {arXiv preprint arXiv:2110.14168},
  year    = {2021}
}

@inproceedings{paiss2023teaching,
  author    = {Paiss, Roni and Ephrat, Ariel and Tov, Omer and Zada, Shiran and Mosseri, Inbar and Irani, Michal and Dekel, Tali},
  title     = {Teaching {CLIP} to Count to Ten},
  booktitle = {ICCV},
  year      = {2023}
}

@article{bai2025qwen25vl,
  author  = {Bai, Shuai and Chen, Keqin and Liu, Xuejing and Wang, Jialin and Ge, Wenbin and Song, Sibo and Dang, Kai and Wang, Peng and Wang, Shijie and Tang, Jun and others},
  title   = {{Qwen2.5-VL} Technical Report},
  journal = {arXiv preprint arXiv:2502.13923},
  year    = {2025}
}

@misc{qwen3vl2026,
  author       = {{Qwen Team}},
  title        = {{Qwen3-VL}: Vision-Language Model Series},
  howpublished = {\url{https://github.com/QwenLM/Qwen3-VL}},
  year         = {2026}
}

@inproceedings{tong2024eyes,
  author    = {Tong, Shengbang and Liu, Zhuang and Zhai, Yuexiang and Ma, Yi and LeCun, Yann and Xie, Saining},
  title     = {Eyes Wide Shut? {E}xploring the Visual Shortcomings of Multimodal {LLMs}},
  booktitle = {CVPR},
  year      = {2024}
}

@inproceedings{tong2024cambrian,
  author    = {Tong, Shengbang and Brown, Ellis and Wu, Penghao and Woo, Sanghyun and Middepogu, Manoj and Akula, Sai Charitha and Yang, Jihan and Yang, Shusheng and Iyer, Adithya and Pan, Xichen and Wang, Ziteng and Fergus, Rob and LeCun, Yann and Xie, Saining},
  title     = {Cambrian-1: A Fully Open, Vision-Centric Exploration of Multimodal {LLMs}},
  booktitle = {NeurIPS},
  year      = {2024}
}

@inproceedings{deepfashionmm2022,
  author    = {Jiang, Yuming and Yang, Shuai and Qiu, Haonan and Wu, Wayne and Loy, Chen Change and Liu, Ziwei},
  title     = {Text2Human: Text-Driven Controllable Human Image Generation},
  booktitle = {ACM SIGGRAPH},
  year      = {2022},
  note      = {DeepFashion-Multimodal dataset}
}

@techreport{cub2011,
  author      = {Wah, Catherine and Branson, Steve and Welinder, Peter and Perona, Pietro and Belongie, Serge},
  title       = {The {Caltech-UCSD} Birds-200-2011 Dataset},
  institution = {California Institute of Technology},
  number      = {CNS-TR-2011-001},
  year        = {2011}
}

@article{picard2021torch,
  author  = {Picard, David},
  title   = {torch.manual\_seed(3407) Is All You Need: On the Influence of Random Seeds in Deep Learning Architectures for Computer Vision},
  journal = {arXiv preprint arXiv:2109.08203},
  year    = {2021}
}

@inproceedings{bouthillier2021accounting,
  author    = {Bouthillier, Xavier and Delaunay, Pierre and Bronzi, Mirko and Trofimov, Assya and Nichyporuk, Brennan and Szeto, Justin and Sepahvand, Nazanin Mohammadi and Raff, Edward and Madan, Kanika and Voleti, Vikram and Kahou, Samira Ebrahimi and Michalski, Vincent and Arbel, Tal and Pal, Chris and Varoquaux, Ga{\"e}l and Vincent, Pascal},
  title     = {Accounting for Variance in Machine Learning Benchmarks},
  booktitle = {MLSys},
  year      = {2021}
}

@inproceedings{dodge2019show,
  author    = {Dodge, Jesse and Gururangan, Suchin and Card, Dallas and Schwartz, Roy and Smith, Noah A.},
  title     = {Show Your Work: Improved Reporting of Experimental Results},
  booktitle = {EMNLP},
  year      = {2019}
}

@inproceedings{bengio2009curriculum,
  author    = {Bengio, Yoshua and Louradour, J{\'e}r{\^o}me and Collobert, Ronan and Weston, Jason},
  title     = {Curriculum Learning},
  booktitle = {ICML},
  year      = {2009}
}
}


\end{document}